\documentclass[letterpaper, 10 pt, conference]{ieeeconf}  
\usepackage[dvipsnames,table]{xcolor}   
\usepackage{booktabs}
\usepackage{multirow}
\usepackage{array}
\usepackage{graphicx}
\usepackage{pifont}
\usepackage{cite}
\usepackage[hidelinks]{hyperref}
\usepackage{amsmath}
\usepackage{amsfonts}
\usepackage{amssymb}
\usepackage{todonotes}
\usepackage[T1]{fontenc}
\usepackage{textcomp}
\usepackage{tikz}

\IEEEoverridecommandlockouts                              

\title{\LARGE \bf
Weight-Space Programming for Autonomous Driving: \\ 
From Benchmarks to a Real Car
}

\author{Bhanuteja Vadlamudi$^{1}$, Aron Distelzweig$^{2}$, Faris Janjo\v{s}$^{2}$, Andreas Look$^{1}$
\thanks{$^1$Coburg University, Germany.}%
\thanks{$^2$Robert Bosch GmbH, Germany.}
}

\begin{document}

\maketitle
\thispagestyle{empty}
\pagestyle{empty}

\begin{abstract}
When a neural network fails in a specific situation, the usual remedy is to collect more data of that situation and to retrain the network. Weight-space programming (WSP) offers an alternative. A large language model (LLM) agent reads the weights of the trained network, works out what individual parts of the network do, and then edits a few weights directly, without gradient descent. In this paper, we apply WSP to neural networks in the context of autonomous driving, in open and closed loop. We study UniAD, because it is one of the most widely used end-to-end planners, and Qwen-Drive, because vision-language driving is a promising new direction in the autonomous driving community. On the nuScenes benchmark, WSP lowers UniAD's open-loop planning error by 9\,\%, but this improvement does not carry over to closed-loop driving in the HUGSIM simulator. When the agent instead edits UniAD directly in closed loop in HUGSIM, driving also improves on held-out scenarios, which show other streets but the same types of traffic. We then ask a harder question: do edits also transfer to traffic conditions that the agent has never seen? To this end, an agent tunes UniAD in only one of HUGSIM's four traffic types (easy, medium, hard and extreme), and we test the result in the other three. We find that gains transfer to a similar traffic type, but not to dissimilar ones. Lastly, we apply WSP to Qwen-Drive on a real 1:6 model car. In a replay of recorded drives, the edits make the car start from standstill in 92\,\% of the frames instead of 17\,\%, and stay behind the stop line at a red light in 81\,\% instead of 79\,\%. We also test the edited network in closed loop on the car itself.
\end{abstract}

\section{Introduction}
In autonomous driving, end-to-end neural networks map camera images directly to a planned path. When such a network fails in a specific situation, for example when the car does not slow down for an oncoming car, the usual remedy is to collect more data of that situation and to retrain or fine-tune the network. This takes time and requires a full training pipeline. It also offers little control, because retraining may change the behavior of the network in many other situations as well.

In conventional software, a bug is handled differently. A developer looks for the faulty line and writes a small fix that others can read and review. The rest of the program stays as it was.

\begin{figure}[t]\centering
\includegraphics[width=\columnwidth]{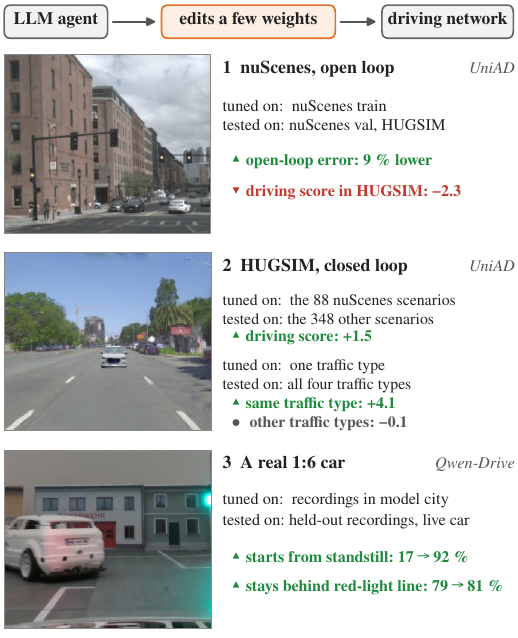}
\caption{Overview. An LLM agent edits a few weights of a driving network. We test the edited networks on nuScenes, in the HUGSIM simulator and on a real model car, always on data that the agent did not use for tuning. Green means better than the original network and red means worse.}\label{fig:roadmap}
\end{figure}

Weight-space programming (WSP)~\cite{takehi2026wsp} brings this way of fixing problems to neural networks. An LLM agent inspects the weights of a trained network and runs the network on chosen inputs to find out what individual hidden units respond to. It then sets new values for a small number of weights. No gradient descent is involved. Instead, the agent reasons about the network in the same way as a programmer reasons about code, and the resulting edit is small enough to be inspected.

In this paper, we apply WSP to neural networks in the context of autonomous driving, in open and closed loop (Fig.~\ref{fig:roadmap}). We study two networks. UniAD~\cite{hu2023uniad} is one of the most widely used end-to-end planners, and Qwen-Drive~\cite{zhou2026qwendrive} represents vision-language driving, a promising new direction in the autonomous driving community. Our experiments follow one question from benchmark to car: if an agent improves a network on the data it can work with, does the network also drive better elsewhere?

We start with the standard open-loop setting. Agents lower UniAD's planning error on nuScenes~\cite{caesar2020nuscenes}, and we then drive the edited networks in closed loop in the HUGSIM simulator~\cite{zhou2024hugsim} to see whether the improvement carries over. Because it does not, we next let the agents work in HUGSIM itself, in two experiments. In the first, agents edit UniAD directly in closed loop on the HUGSIM scenarios that are built from nuScenes streets, and we test the result on all other HUGSIM scenarios. These held-out scenarios show other streets, but the same types of traffic. In the second, we ask a harder question, namely whether edits also transfer to traffic conditions that the agents have never seen: agents tune UniAD in only one of the four HUGSIM traffic types (easy, medium, hard and extreme, as shown in Fig.~\ref{fig:traffic}), and we test in the other three. Lastly, we apply WSP to Qwen-Drive running on a real 1:6 model car.

In summary, our contributions are as follows.
\begin{itemize}
\item We apply WSP to neural networks in the context of autonomous driving, namely UniAD and Qwen-Drive, on public benchmarks in open and closed loop and on a real model car.
\item We show that WSP lowers UniAD's open-loop error on nuScenes by 9\,\%, and that, when applied directly in closed loop, it also improves driving on unseen HUGSIM scenarios, by up to 1.5 points or 5\,\% of the original driving score.
\item We study when edits transfer: gains carry over between similar traffic types, but neither from open loop to closed loop nor between dissimilar traffic types.
\end{itemize}

\section{Related Work}\label{sec:related}
\textbf{End-to-end and vision-language driving.} End-to-end driving networks learn the whole path from sensor input to a planned trajectory in one model~\cite{chen2024e2esurvey}. ST-P3~\cite{hu2022stp3} and UniAD~\cite{hu2023uniad} combine perception, prediction and planning in a single network, and VAD~\cite{jiang2023vad}, VADv2~\cite{jiang2024vadv2}, SparseDrive~\cite{sun2024sparsedrive}, TransFuser~\cite{chitta2023transfuser} and DiffusionDrive~\cite{liao2025diffusiondrive} follow the same idea with other scene representations and planning heads. A second line of work builds the planner on a large language or vision-language model, so that the network can follow instructions or reason about the scene in words~\cite{mao2023gptdriver,shao2024lmdrive,sima2024drivelm,tian2024drivevlm,hwang2024emma}. Qwen-Drive~\cite{zhou2026qwendrive} belongs to this second group. All of these networks are improved in the usual way, by collecting more data and training again. We study a different way of improving them, and we use one network from each group.

\textbf{Open-loop and closed-loop evaluation.} End-to-end planners are often compared by their open-loop error on recorded drives, although this error does not reliably predict how well a network drives~\cite{codevilla2018offline,dehaan2019causal,zhai2023admlp,li2024egostatus,dauner2023pdm}. Closed-loop evaluation avoids this problem, because the plan actually moves the car, but it needs a simulator. A common choice is CARLA~\cite{dosovitskiy2017carla}, which the Bench2Drive benchmark~\cite{jia2024bench2drive} builds on, but CARLA renders synthetic graphics that look different from real camera images. nuPlan~\cite{caesar2021nuplan} simulates from real recordings, and NAVSIM~\cite{dauner2024navsim} offers a simplified variant in which the plan is rolled out for a few seconds while the other road users do not react. Recent simulators render new camera views from reconstructed real scenes, so that camera-based planners can be tested in closed loop~\cite{yang2023unisim,ljungbergh2024neuroncap,zhou2024hugsim}. We use both open-loop and closed-loop evaluation, because an edit that improves one does not necessarily improve the other.

\textbf{Editing trained networks.} Our work is closest to methods that change a trained network locally instead of retraining it. Model editing rewrites, for example, single facts in a language model~\cite{meng2022rome,meng2023memit,mitchell2022mend} or a single rule in a vision model~\cite{bau2020rewriting,santurkar2021editing}. Editable training prepares a network so that single mistakes can be corrected later~\cite{sinitsin2020editable}, and network repair fixes specific failures with small weight changes~\cite{sotoudeh2021repair,usman2021nnrepair,fu2022repair,sohn2023arachne}. Task arithmetic adds or removes whole skills by adding weight differences~\cite{ilharco2023task}, and activation steering changes the behavior of a network at run time without touching its weights~\cite{turner2023actadd,zou2023repe}. In all of these methods, a human designs the editing procedure, and the procedure itself usually relies on gradients or on a fixed closed-form update.

\textbf{Understanding networks and LLM agents.} Editing individual weights directly, without gradient descent, requires knowing what the parts of the network do. Interpretability research has shown that individual units and small circuits of a network can be understood~\cite{olah2020zoom,wang2023ioi}. 
LLM agents now solve software engineering tasks~\cite{yang2024sweagent} and carry out machine-learning research~\cite{chan2025mlebench,wijk2025rebench,lu2024aiscientist}. In robotics, LLMs write policy code~\cite{liang2023cap} and reward functions~\cite{ma2024eureka}.
WSP~\cite{takehi2026wsp} combines both developments: the LLM agent itself decides what to inspect and which weights to change. Fan et al.~\cite{lmrewrite2026} recently applied the same idea to language models. In our work, the agent writes the weights of a driving policy directly, and we test whether its edits hold on unseen data, in closed loop and on a real car.

\section{Method and Benchmarks}\label{sec:method}
This section describes how an agent edits a network and how we evaluate the result in open and closed loop.

\subsection{Weight-Space Programming}
\textbf{Task.} A driving network with weights $\theta$ turns camera images into a planned path. UniAD, for example, turns six camera images into a path for the next 3\,s. The agent receives the weights $\theta$, the network's code and a \emph{tuning set}, which consists either of recorded drives or of simulated scenarios. It also receives a goal, such as a lower planning error or a higher driving score. The agent tries edits, measures their effect on the tuning set, and finally returns edited weights $\theta'$. We then test $\theta'$ on data that the agent did not have during editing.

\textbf{Rules.} As the agent we use Claude Opus 5.5 in Claude Code~\cite{claudecode}. It works without a human in the loop, in a containerized environment with access to one A40 GPU. Two rules define WSP in our experiments. First, the agent may change only weights, not the architecture or the code. Second, it may not use gradients, which rules out backpropagation, optimizers and automated searches over many parameters. The agent may run forward passes, do small closed-form computations such as a least-squares fit, and choose among a few candidates that it has measured.

\textbf{Sessions and chains.} A \emph{session} is one uninterrupted run of the agent with a fixed time limit of 1, 2, 4 or 8 hours. Because a single session is short for this kind of work, agents work in \emph{chains}: a sequence of sessions of the same length, each of which continues from the files and weights that the previous session left behind. Every chain has 24 hours in total. A chain with 1-hour sessions therefore consists of 24 short sessions, and a chain with 8-hour sessions of three long ones. After each session, we evaluate the delivered network and report the result to the next session.

The resulting edits are small. Even the largest one changes only about 76{,}000 values, which is 0.06\,\% of UniAD's weights.

\begin{figure}[t]\centering
\includegraphics[width=\columnwidth]{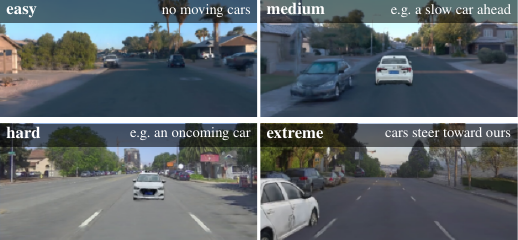}
\caption{The four traffic types in HUGSIM.}\label{fig:traffic}
\end{figure}

\subsection{Benchmarks}
\textbf{Open loop.} In open-loop evaluation, the network sees recorded drives, and each planned path is compared with the path that the human driver actually took. The plan never moves the car. We use the nuScenes validation set~\cite{caesar2020nuscenes} and report the usual L2 error between the planned and the driven path, averaged over horizons of 1, 2 and 3\,s.

\textbf{Closed loop.} In closed-loop evaluation, the planned path actually moves the car, so the network sees the consequences of its own decisions. We use HUGSIM~\cite{zhou2024hugsim}, which renders camera images from 3-D reconstructions of real streets~\cite{kerbl2023gaussian}. Its 436 scenarios are built from 81 street scenes taken from four datasets: nuScenes, KITTI-360, Waymo and PandaSet. Each scenario places one of four traffic types on a street (Fig.~\ref{fig:traffic}). In \emph{easy} traffic there are no moving cars. \emph{Medium} traffic has, for example, a slow car ahead, and \emph{hard} traffic an oncoming car. In \emph{extreme} traffic, other vehicles actively steer toward our car.

A simulated drive ends when the car reaches the goal, collides, leaves the route by more than 10\,m, or after a time limit of 100\,s. HUGSIM summarizes all drives in one driving score (HD) between 0 and 100. For each drive, it multiplies the completed share of the route, RC, with a score per frame,
\begin{equation}
\mathrm{HD}=\mathrm{RC}\cdot\tfrac{1}{T}\textstyle\sum_{t}\mathrm{NC}_t\,\mathrm{DAC}_t\,(5\,\mathrm{TTC}_t+2\,\mathrm{C}_t)/7,\label{eq:hd}
\end{equation}
where the frame score is high when the car does not collide (NC), stays on the drivable area (DAC), keeps a long time to collision (TTC) and drives comfortably (C). A high score therefore requires both making progress and driving safely.

\textbf{How we report results.} In HUGSIM, the original UniAD reaches a driving score of 30.0. Throughout the paper, we report the result of an edited network as the change of this score against the original, in points.

\section{nuScenes: From Open Loop to Closed Loop}\label{sec:open}
Our first experiment uses the most common setting for end-to-end planners. The agents' task was to lower UniAD's open-loop planning error on nuScenes. They received the nuScenes training data and had to fit and select their edits on it. We ran four chains, with sessions of 1, 2, 4 and 8 hours. After each session, the agent was told the validation error of the network it had delivered.

\begin{figure}[t]\centering
\includegraphics[width=\columnwidth]{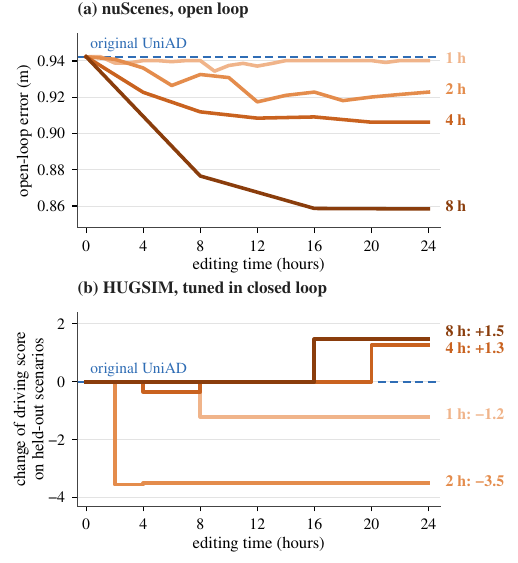}
\caption{Results over editing time, against the original UniAD (dashed line). Each line is one chain, labeled by its session length. (a)~Open-loop error on nuScenes. (b)~Agents that edited UniAD in closed loop on the 88 HUGSIM scenarios built from nuScenes streets: change of the driving score on the 348 scenarios from other datasets, for the network that each chain delivered last.}\label{fig:progress}
\end{figure}

\textbf{WSP lowered the open-loop error.} All four chains lowered the error, and longer sessions gave larger gains (Fig.~\ref{fig:progress}a). The chain with 8-hour sessions was the most successful. It lowered the error from 0.942 to 0.858\,m, a reduction of 9\,\%. It also lowered the collision rate that the nuScenes evaluation reports, from 0.29 to 0.22\,\% averaged over the three horizons, while the other chains left the collision rate nearly unchanged.

\textbf{Closed-loop driving did not improve.} We then drove the final networks of all four chains in the 436 HUGSIM scenarios. None of them scored higher than the original; all four drove worse. The network of the 8-hour chain, which had the lowest open-loop error, scored 2.3 points lower in closed loop (a lower driving score is worse), and the other three chains ended between 1.0 and 2.4 points lower.

\textbf{Why the gain did not carry over.} A closer look at the edits explains this result. UniAD plans poorly on the first frame of each recorded scene, because it has no earlier frame to use as context. The agents discovered this weakness and learned to correct these first plans. In the open-loop evaluation, the first frames make up only about 3\,\% of all frames, but they carry 79\,\% of the 8-hour chain's improvement. A simulated drive, however, has only one first frame, so the correction affects one plan among hundreds.

It is well known that the open-loop error is a weak guide to driving quality~\cite{codevilla2018offline,li2024egostatus}. Our result shows that the same holds for improvements found by an LLM agent. The agent improved exactly what it was asked to improve, but this was not what matters for closed-loop driving.

\section{HUGSIM: Tuning in Closed Loop}\label{sec:closed}
Since the open-loop gains did not carry over to driving, we next let the agents edit UniAD directly in closed loop, so that they can observe how their edits change the drive itself. The agents' task was now to raise the HUGSIM driving score.

HUGSIM splits its traffic types by difficulty into easy, medium, hard and extreme (Fig.~\ref{fig:traffic}). We use HUGSIM in two different settings. In the first, the agents can simulate the scenarios that are built from nuScenes streets, which contain all four traffic types, and we test on the scenarios built from other street datasets. In the second, the agents can simulate only one traffic type, for example only hard traffic, and we test in the other three types, in this example easy, medium and extreme traffic. This second setting is our test of whether edits transfer to unseen conditions.

\subsection{Tuning Directly in Closed Loop}
\textbf{Setup.} In the first setting, the agents could simulate the 88 HUGSIM scenarios that are built from nuScenes streets, the data on which UniAD was trained. After every session, they received our evaluation on these scenarios. We test on the other 348 scenarios, which are built from KITTI-360, Waymo and PandaSet streets and which the agents could not access. As before, we ran four chains with sessions of 1, 2, 4 and 8 hours.

\textbf{Result.} Fig.~\ref{fig:progress}(b) shows the score on the unseen scenarios over editing time. The two chains with the longest sessions improved it: the chain with 8-hour sessions by 1.5 points and the chain with 4-hour sessions by 1.3 points. For comparison, two evaluations of the unchanged original differ by 1.3 points on these scenarios, so these gains are small. The two chains with short sessions did not improve the score. The chain with 1-hour sessions ended 1.2 points below the original, and the chain with 2-hour sessions, which simply made every plan 5\,\% faster, ended 3.5 points below it.

Both improvements appeared only after 16 and 20 hours of editing. Since a single simulated drive takes minutes, closed-loop editing needs long sessions to test enough ideas.

\begin{figure*}[t]\centering
\includegraphics[width=\textwidth]{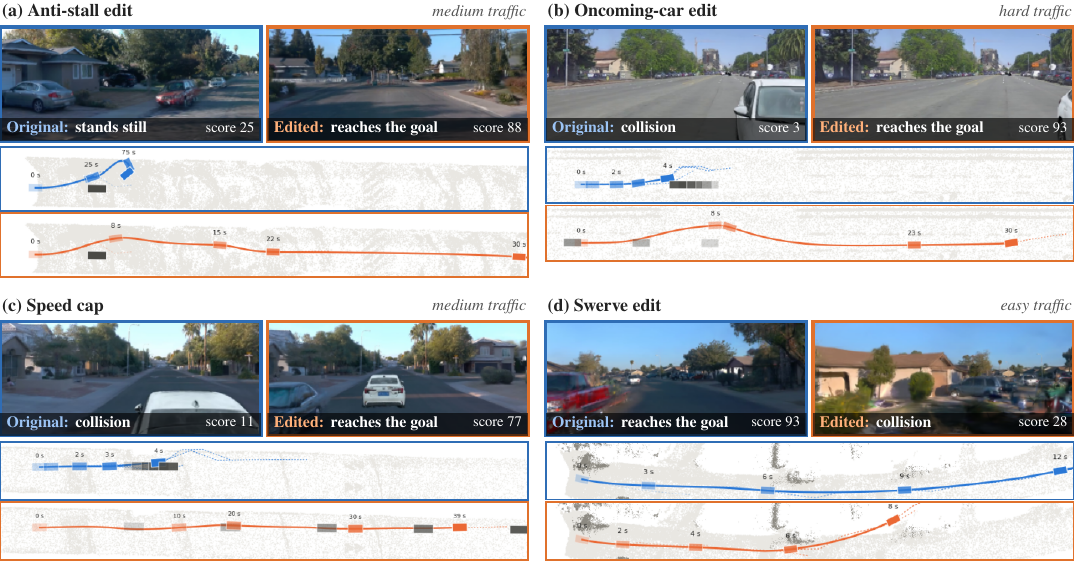}

\vspace{4pt}{\footnotesize\renewcommand{\arraystretch}{1.1}
\begin{tabular*}{\textwidth}{@{\extracolsep{\fill}}lccccc@{}}\toprule
\% of the 436 HUGSIM drives & reaches the goal & collides with a car & collides with static objects & leaves the route & time limit \\\midrule
original & 26.4 & 42.0 & 23.9 & 3.2 & 4.6 \\
anti-stall edit & \textbf{31.0} & 41.7 & 22.9 & 4.4 & \textbf{0.0} \\
oncoming-car edit & 29.4 & 38.5 & 22.9 & 5.0 & 4.1 \\
speed cap & 27.5 & 42.9 & 22.5 & 1.8 & 5.3 \\
swerve edit & 20.9 & 25.2 & \textbf{42.0} & 5.3 & 6.7 \\\bottomrule
\end{tabular*}}

\caption{How the four edits behave. (a--d)~One HUGSIM drive each, picked by hand. Camera frames show the original and the edited network at the same moment; below them is a bird's-eye view of the first 95\,m of each drive (dark boxes: other cars). (a)~The anti-stall edit keeps creeping past a parked car where the original stops. (b)~The oncoming-car edit moves left and lets the oncoming car pass. (c)~The speed cap follows the slow car ahead instead of hitting it. (d)~The swerve edit, tuned in extreme traffic, swerves in easy traffic, where no car moves, and hits the roadside. The table shows how all 436 drives end.}\label{fig:edits}
\end{figure*}

\textbf{The anti-stall edit.} The two successful chains, with 4-hour and 8-hour sessions, wrote the same kind of edit independently of each other. Both had noticed the same failure of the original network: in 20 of the 436 drives, the car stopped, for example beside a parked car, and did not start again until the time limit ended the drive (Fig.~\ref{fig:edits}a).

To fix this, the agents added a small rule to UniAD's planner: when the planned speed is very low, push the planned path a little forward, so that the car starts to creep instead of standing still. The rule needs only one hidden unit, which the agents rewired for this purpose. The unit first reads the planned speed $\hat v$ from the planner's internal features. It then computes $u=\mathrm{ReLU}(1.2\,\mathrm{m/s}-\hat v)$, which is zero whenever the planned speed is above 1.2\,m/s and grows as the speed falls toward zero. 

With this \emph{anti-stall edit}, none of the 436 drives ended at the time limit, and the share of drives that reach the goal rose from 26.4 to 31.0\,\% (table in Fig.~\ref{fig:edits}). The edit is not free of side effects. Its agent reported that it does worse in scenes where the original correctly waits behind a static car until an oncoming car has passed.

\begin{table}[t]\centering
\caption{Median Change of the Driving Score (Points) by Tuned and Tested Traffic Type}\label{tab:transfer}
\footnotesize\setlength{\tabcolsep}{5.5pt}\renewcommand{\arraystretch}{1.2}
\begin{tabular}{@{}lcc|cc}\toprule
 & \multicolumn{4}{c}{tested on}\\\cmidrule(l){2-5}
 & \multicolumn{2}{c|}{\emph{no car toward ours}} & \multicolumn{2}{c}{\emph{cars toward ours}}\\
tuned on & easy & medium & hard & extreme \\\midrule
easy & \cellcolor{green!70!black!8}+0.2 & \cellcolor{green!70!black!13}+0.9 & \cellcolor{red!14}$-$1.1 & 0.0 \\
medium & \cellcolor{green!70!black!18}+1.6 & \cellcolor{green!70!black!50}+5.8 & \cellcolor{green!70!black!11}+0.6 & \cellcolor{red!30}$-$3.2 \\\hline
hard & \cellcolor{red!8}$-$0.3 & \cellcolor{red!8}$-$0.2 & \cellcolor{green!70!black!37}+4.1 & \cellcolor{green!70!black!30}+3.2 \\
extreme & \cellcolor{red!30}$-$3.1 & \cellcolor{red!14}$-$1.0 & \cellcolor{green!70!black!11}+0.7 & \cellcolor{green!70!black!38}+4.2 \\\bottomrule
\end{tabular}

\vspace{2pt}\parbox{\columnwidth}{\scriptsize Each traffic type was tuned by four chains (sessions of 1, 2, 4 and 8 hours). From each chain we take one network, the one that scored best on the chain's own traffic type. Each cell is the median score change of these four networks against the original; for example, the four networks tuned in medium traffic gained 5.8 points in medium traffic. Green cells are gains and red cells are losses, and a stronger color means a larger change. For comparison, two evaluations of the unchanged original network differ by 1.5, 0.6, 3.8 and 0.1 points in the four columns. Scenarios per column: 80, 157, 96, 103.}
\end{table}

\subsection{Transfer Between Traffic Types}
\textbf{Setup.} In the second setting, we ran 16 chains, four for each traffic type (easy, medium, hard and extreme), again with sessions of 1, 2, 4 and 8 hours. Each chain could simulate only the scenarios of its own traffic type and could not access the other three types during editing. The task stated that the final score covers all 436 scenarios, so the agents knew their edits should generalize, but they could test them only in one type of traffic.

\textbf{How we summarize the chains.} Each chain delivers several networks, one after each session. From each chain, we take one network, namely the one that scored best on the chain's own traffic type, and evaluate it on all four traffic types. For every pair of tuned and tested traffic type, this gives four networks, one from each of the four chains tuned on that type. Table~\ref{tab:transfer} reports the median score change of these four networks against the original.


\textbf{Gains on the tuned traffic type.} The diagonal of Table~\ref{tab:transfer} shows how the networks did on the traffic type they were tuned on. Of the 16 chains, 13 improved the score on their own traffic type, and the median gain over all 16 chains was 4.1 points. The gain was largest in medium traffic, with a median of 5.8 points. We then look at the same 16 networks on the traffic types that their agents could not simulate. Each network has three such types, which gives 48 score changes in total. Their median is $-0.1$ points, so overall the networks neither gained nor lost on the other traffic types.

\textbf{Transfer depends on similarity.} This overall value hides an interesting structure, which becomes visible when we look at the individual cells of Table~\ref{tab:transfer}. The four types form two groups: easy and medium traffic, where no car drives toward ours, and hard and extreme traffic, where cars do.

Within a group, edits transferred. All four cells that pair two similar traffic types are gains: the networks tuned in medium traffic also gained 1.6 points in easy traffic, and the networks tuned in hard traffic also gained 3.2 points in extreme traffic. One of the chains tuned in hard traffic wrote the \emph{oncoming-car edit}, which enlarges oncoming cars in UniAD's prediction of occupied space, so that the planner keeps more distance from them (Fig.~\ref{fig:edits}b). This edit gained 4.4 points in extreme traffic, which its agent had never seen.

Between the two groups, however, the picture is different. Of the eight cells that pair dissimilar traffic types, six are losses, one is zero, and the only gain is 0.6 points. All four chains tuned in extreme traffic lost in easy traffic, with a median of 3.1 points, and all four chains tuned in medium traffic lost in extreme traffic, with a median of 3.2 points.

\textbf{Two examples.} Fig.~\ref{fig:edits}(c,\,d) shows two edits that illustrate why gains do not carry over between dissimilar traffic.

The \emph{speed cap} was written by a chain tuned in medium traffic. It pulls planned speeds above 4\,m/s halfway back toward 4\,m/s. Behind a slow car, this prevents a collision, and the edit gained 11.9 points in medium traffic. In extreme traffic, however, the slower car is still next to an adversarial vehicle when that vehicle cuts in, and the edit lost 4.2 points.

The \emph{swerve edit} was written by a chain tuned in extreme traffic. Its agent built a vehicle detector into the planner, and the edit shifts the planned path sideways whenever this detector fires. It gained 5.8 points in extreme traffic. But the detector also fires in easy traffic, where no vehicle moves. When we evaluated this network on the easy scenarios, its driving score was 16.6 points below that of the original. Over all scenarios, 42.0\,\% of its drives ended in a collision with a static object.



\section{A Real Car with Qwen-Drive}\label{sec:car}
The experiments so far used one network, UniAD, and a simulator. In our last experiment, we apply WSP to a different kind of network, the vision-language driving network Qwen-Drive, and to a real model car.

\textbf{Setup.} On a 1:6 model car, we run Qwen-Drive~\cite{zhou2026qwendrive}, an open vision-language driving network, using only the front camera. Qwen-Drive works in two stages. It first writes one sentence about the scene, such as ``Stop for the red traffic light at the intersection''. A planner then turns this sentence and the car's recent motion into a path for the next 5\,s. The car drives in a model city with streets, buildings and traffic lights.

The original network often did not act as its own sentence said. For example, a car that stood on a clear road usually stayed standing, even when the sentence said to go.

\begin{figure}[t]\centering
\includegraphics[width=.92\columnwidth]{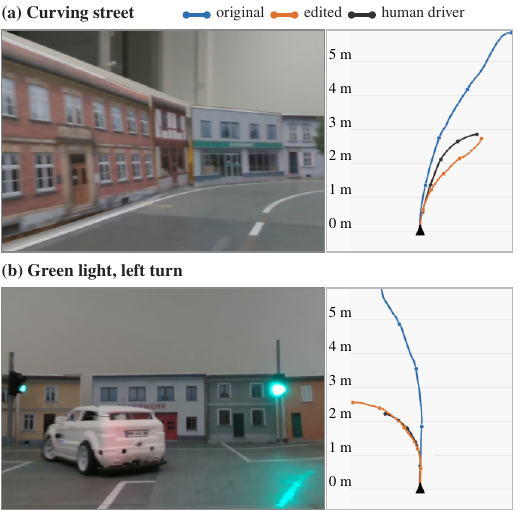}
\caption{Replay of Qwen-Drive in the model city. In two scenes chosen for illustration, the edited plan follows the human driver and the original does not.}\label{fig:car}
\end{figure}

\textbf{Edits.} The agents followed the same experimental procedure as in the previous sections: they worked in several chains of sessions on recordings from the model city, and gradient-based methods were not allowed. The overall result is a network with three edits. The first strengthens one attention head, so that a standing car starts when the sentence says go. The second strengthens five attention heads that read the stop sentence, so that a moving car stops when the sentence says stop. The third uses three hidden units to cancel acceleration spikes in the motion input. We replayed the edited network on 1{,}402 held-out frames that the agents had no access to during tuning.

\textbf{Result.} We report two measures that can be checked directly on the recordings (Table~\ref{tab:car}, Fig.~\ref{fig:car}). The first is whether a car that stands on a clear road starts to drive. With the edits, the planned path started in 92.0\,\% of these frames instead of 16.6\,\%. This improvement came mostly from a better agreement between the planned path and the sentence. The sentences of the original network already recognized that the car should start driving, but its planned path did not follow them. The second measure is whether the planned path stays behind the stop line when the traffic light is red. Here the edited network was slightly better than the original, with 81.3\,\% instead of 78.7\,\% of the frames.

Finally, we drove both networks live on the car in the model city, in closed loop. We rated the plans of these drives only by hand, so we treat them as a first qualitative check and not as a measurement. In this check, the edited network produced fewer bad plans than the original.

\begin{table}[t]\centering
\caption{Qwen-Drive Before and After the Three Edits}\label{tab:car}
\footnotesize\setlength{\tabcolsep}{4pt}\renewcommand{\arraystretch}{1.2}
\begin{tabular}{@{}lcc@{}}\toprule
\% of frames in which the planned path \ldots & original & edited \\\midrule
starts driving from standstill on a clear road & 16.6 & \textcolor{green!45!black}{\textbf{92.0}} \\
stays behind the stop line at a red light & 78.7 & \textcolor{green!45!black}{\textbf{81.3}} \\\bottomrule
\end{tabular}

\vspace{2pt}\parbox{\columnwidth}{\scriptsize Replay of 1{,}402 frames of model-city drives that no agent saw. First row: a standing car on a clear road whose sentence says go. Second row: frames with a red light and a stop line ahead; the planned path must not reach the stop line.}
\end{table}

\section{Discussion and Limitations}\label{sec:discussion}
\textbf{What we learned.} In all our experiments, WSP improved what the agents could measure: the open-loop error on nuScenes, the closed-loop score on the tuning traffic in HUGSIM, and starting from standstill on the real car. Whether these gains carried over depended on how similar the test conditions were. They carried over to unseen streets with the same traffic types and between similar traffic types, but not from open loop to closed loop and not between dissimilar traffic types. 

\textbf{Practical advice.} Two lessons follow from these observations. First, the conditions used for tuning should be similar to the conditions in which the network is tested and used, because edits transferred between similar traffic types but not between dissimilar ones. Second, the agents need enough compute time to test their hypotheses. In closed loop, a single simulated drive takes minutes, and only the chains with long sessions found edits that also improved driving on unseen scenarios.

\textbf{Limitations.} We used one LLM and one simulator, ran only one chain per condition, and evaluated each edited network once. We did not compare against gradient-based fine-tuning, because we assume that the released networks were already trained to convergence. Finally, the edits are small but not free: over all UniAD experiments, the agent sessions added up to 374 hours of editing time, each on one GPU.

\section{Conclusion}\label{sec:conclusion}
Weight-space programming lets an LLM agent improve a driving network by editing a few of its weights,  without gradient descent. On nuScenes, agents lowered UniAD's open-loop error by 9\,\%, but this did not improve driving in closed loop. When the agents edited UniAD directly in closed loop in HUGSIM, driving also improved on unseen scenarios, most clearly through a single rewired hidden unit that stopped the car from stalling. Gains transferred between similar traffic types but not between dissimilar ones. On a real car, three edits to Qwen-Drive made the car start from standstill far more often and stay behind the stop line at red lights slightly more often. Overall, WSP is a promising tool for small, readable fixes of driving networks.

Future work could let agents tune on a mix of traffic types, since edits transferred only to similar traffic, and compare WSP against gradient-based fine-tuning and random edits of the same size. Repeating each condition several times would show how much the results vary between runs. Applying WSP to further driving networks and to longer closed-loop tests on the real car is a natural next step.


\bibliographystyle{IEEEtran}
\bibliography{main}

\end{document}